\documentclass[letterpaper]{article} 
\usepackage{aaai2027}  
\nocopyright
\usepackage[hyphens]{url}  
\usepackage{graphicx} 
\usepackage{natbib}  
\usepackage{caption} 
\usepackage{algorithm}
\usepackage{algpseudocode}

\usepackage[table]{xcolor} 

\definecolor{lightblue}{RGB}{220, 235, 252}

\usepackage{amsmath}
\usepackage{amssymb}
\usepackage{xcolor} 
\usepackage{color}
\usepackage{multirow}
\usepackage{subcaption}
\usepackage{newfloat}
\usepackage{listings}
\DeclareCaptionStyle{ruled}{labelfont=normalfont,labelsep=colon,strut=off} 
\floatstyle{ruled}
\newfloat{listing}{tb}{lst}{}
\floatname{listing}{Listing}

\usepackage{booktabs}

\title{Emotion-Disentangled Memory Management Framework for LLM Agents}

\author{
    Peng Liu\textsuperscript{\rm 1},
    Jihao Zhao\textsuperscript{\rm 1},
    Zhen Tao\textsuperscript{\rm 1},
    Yansong Zhang\textsuperscript{\rm 1},\\
    Cuiping Li\textsuperscript{\rm 1},
    Suyun Zhao\textsuperscript{\rm 1},
    Zhiyu Li\textsuperscript{\rm 2},
    Hong Chen\textsuperscript{\rm 1}\corresponding
}
\affiliations{
    \textsuperscript{\rm 1}School of Information, Renmin University of China, Beijing, China\\
    \textsuperscript{\rm 2}MemTensor (Shanghai) Technology, Shanghai, China\\
    cs\_liupeng@ruc.edu.cn
}

\begin{document}

\maketitle

\begin{abstract}

Large Language Models (LLMs) and memory system agents have become essential for long-term conversational interactions. 
However, existing LLM-based conversational agents typically treat emotional information as general contextual tokens, resulting in uniform memory processing that dilutes personalization and undermines user trust.
To bridge this gap, we propose an \textbf{E}motion-Disentangled \textbf{M}emory \textbf{M}anagement Framework for LLM \textbf{A}gents (\textbf{EMMA}).
First,  we introduce an \textbf{A}ffective \textbf{R}outing \textbf{G}ate Network (\textbf{ARG-Net}) that decouples memory encoding into two distinct routes: an affective route preserving sentiment polarity and intensity, and a contextual route capturing factual event progress. This disentanglement prevents emotional decay during memory consolidation.
Second, we design a dynamic information maintenance and archival module that continuously updates high-frequency memories while offloading low-frequency information into long-term storage. 
To balance speed and accuracy, we propose a two-stage hybrid retrieval method that jointly accesses memories across both high-frequency memory pools and low-frequency vector databases.
We evaluate our framework on EvoEmo and HLME datasets across five core metrics. Results show consistent superiority over state-of-the-art baselines in effectiveness and efficiency, with over 10\% gains in emotional recall, personalization alignment, and dialogue consistency.

\end{abstract}


\section{Introduction}

Human memory mechanisms do not function as an undifferentiated full-scale storage. Instead, they are highly driven by emotion, rendering human memory inherently selective and biased.
Cognitive neuroscience~\cite{labar2006cognitive} indicates that the amygdala acts as a core emotional regulator, leveraging affective arousal to directly mediate and enhance memory encoding, consolidation, and long-term retrieval within the hippocampus and prefrontal cortex. 
This biological modulation significantly elevates the selective long-term consolidation efficiency of events with high emotional information, ultimately driving the formation of enduring and vivid flashbulb memories.

Large Language Models and memory system agents do not differentiate when processing emotion-related information, but instead treat it through standard semantic processing methods. In the vast flow of daily dialogue, this drowns out emotionally significant information. For instance, the system cannot distinguish whether buying my favorite cake today or losing my dog today has a greater impact on me. In vector space, the weight of both events is determined solely by literal word meaning, rather than psychological significance.

\begin{figure}[!htbp]
\centering
\includegraphics[width=0.95\columnwidth]{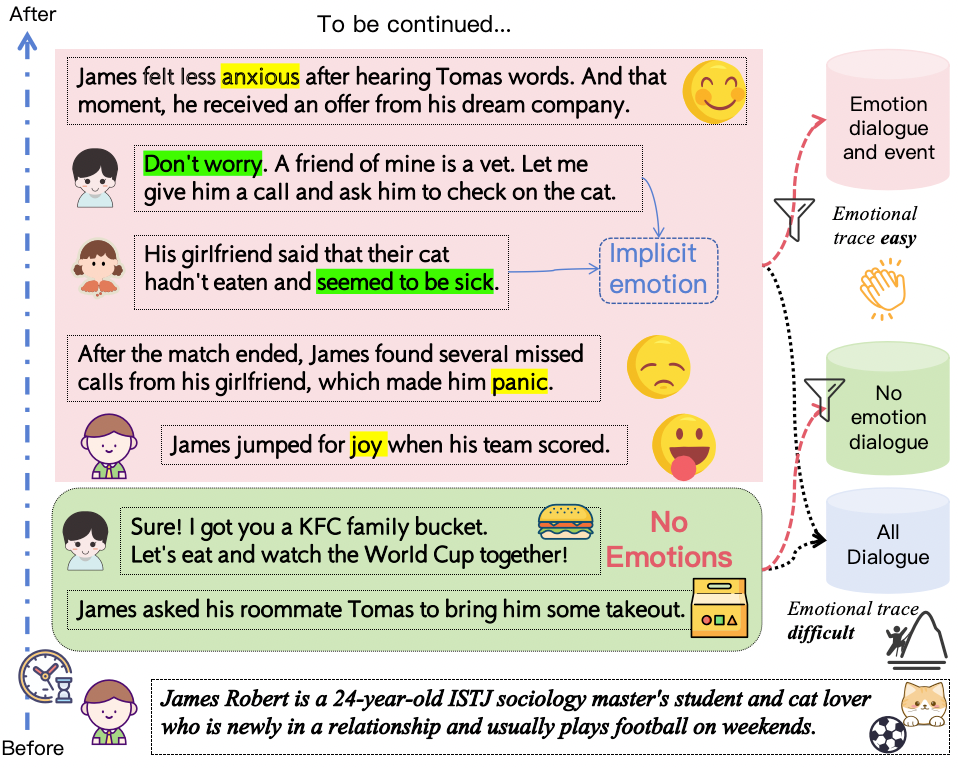} 
\caption{
Motivating Example.
In contrast to traditional approaches that consolidate all historical contexts within a monolithic repository, our propose method to overcome the inherent difficulties of tracking and reasoning about subtle emotional trajectories over extended interactions.
}
\label{fig1}
\end{figure}

In recent NLP research, affective intelligence in dialogue systems has drawn increasing attention. However, capturing, tracking, and processing subtle emotional dynamics across extended interactions remains a critical challenge.
Conversational emotion recognition (CER) frameworks~\cite{yang2025semantic, zha2025dual} and empathetic generation models effectively identify local affective signals, yet they operate primarily as short-term discriminative or reactive systems lacking persistent memory.
Conversely, long-dialogue memory management architectures, such as Generative Agents~\cite{park2023generative}, MemoryBank~\cite{zhong2024memorybank}, and HiMem~\cite{zhang2026himem}, maintain multi-turn histories through topic-based slicing or psychological forgetting curves.
However, their memory consolidation processes rely heavily on flat semantic similarity and heuristic importance, failing to leverage emotional arousal as a dynamic driver for memory updates.
To incorporate affective context, recent emotion-aware retrieval architectures integrate explicit emotional vectors~\cite{huang2024emotional} or multi-dimensional affect scoring~\cite{wang2026reg, wang2026affectagent}.
Despite these advances, existing approaches evaluate emotional channels via static, isolated encodings on individual utterances, thereby overlooking the implicit emotional propagation and temporal evolution that accumulate over time.
Crucially, current infrastructures treat retrieval as a passive and stateless procedure during inference, failing to dynamically track evolving emotional intensity to actively reorganize or consolidate the underlying memory pool.
As illustrated in Figure~\ref{fig1}, conventional monolithic memory approaches struggle to reason about subtle emotional trajectories, leading to affective incoherence in persistent interactions.


To address these challenges, we propose EMMA, an emotion-disentangled memory management framework for LLM agents. EMMA effectively decouples affective and contextual information during memory processing, enabling differentiated memory encoding through the Affective Route and the Contextual Route. 
By disentangling affective information from general conversational knowledge, EMMA addresses the limitations of the traditional semantic-centric \textit{one-size-fits-all} processing paradigm adopted by existing large language models and memory systems. Specifically, EMMA integrates an Affective Routing Gate Network (ARG-Net) for adaptive emotional memory routing, a dynamic information maintenance and archival module for continuously updating high-frequency memories while offloading low-frequency information into long-term storage, and a two-stage hybrid retrieval method for jointly accessing memories from high-frequency memory pools and low-frequency vector databases. Together, these components provide a closed-loop solution for affective tracking, memory evolution, and personalized interaction in long-term conversations. We systematically evaluate EMMA on the EvoEmo and HLME long-term emotional conversation datasets comprehensive five core metrics, with comprehensive comparisons against various baselines. Experimental results demonstrate that EMMA achieves significant improvements in both affective processing effectiveness and execution efficiency.

In summary, our main contributions are as follows:

\begin{itemize}

    \item We propose EMMA, an emotion-disentangled memory management framework for LLM agents, introducing an ARG-Net to adaptively route memories through the Affective Route and the Contextual Route.

    \item We develop a dynamic memory maintenance and archival module that adaptively updates high-frequency memories and offloads low-frequency information into long-term storage for efficient memory evolution.

    \item We propose a two-stage hybrid retrieval method that integrates high-frequency memory pools and low-frequency vector databases to achieve efficient and accurate memory access in long-term conversations.

\end{itemize}

\section{Related Work}

\subsection{Emotional Support Conversational Systems}
Emotional Support Conversation (ESC) guides users through distress via structured, multi-turn psychological strategies. Building on foundational strategy-driven benchmarks~\cite{liu2021towards}, subsequent works integrate commonsense knowledge and mixed-initiative state tracking for deeper therapeutic reasoning~\cite{tu2022misc, deng2023knowledge}. Recently, LLM-based approaches leverage synthetic augmentation~\cite{zheng2023augesc}, direct support deployment~\cite{zheng2023building}, and preference alignment to mitigate strategy biases~\cite{kang2024can}. However, existing ESC paradigms remain confined to localized, single-session scopes, heavily optimizing short-horizon strategies while lacking stateful memory to track how user emotional baselines and triggers evolve across multi-session interactions.

\subsection{Affective Tracking, Update, and Retrieval}
To capture emotional nuances, Conversational Emotion Recognition (CER) benchmarks~\cite{poria2019meld, majumder2019dialoguernn} established turn-level affective tracking, while recent LLM-based architectures~\cite{yang2024emollm} model complex multi-turn emotional shifts. Moving beyond static classification, cognitive frameworks~\cite{abdel2017tree} and dynamic memory approaches~\cite{lu2025dynamic} explore structured emotion topologies and Bayesian updates over long interactions. Concurrently, affective RAG paradigms~\cite{rasool2025emotion} leverage dense emotional embeddings to align retrieval with user affect, grounded in cognitive evidence that arousal modulates memory access~\cite{kensinger2020retrieval}. Nevertheless, recent agent benchmarks~\cite{liu2026mememo} expose a structural disconnect: tracking, updating, and retrieval remain strictly uncoupled. Current systems treat retrieval as stateless execution, failing to let evolving emotional trajectories actively reorganize the underlying long-term memory.

\section{Problem Definition}

Let $x_t$ denote the conversational input to the dialogue system at time step $t$, and $y_t$ represent the generated response. To model the continuous accumulation and evolution of experiences, the dynamic memory pool of the system at time step $t$ is formalized as $\mathcal{M}_t = \{m_1, m_2, \dots, m_{N_t}\}$, where $N_t$ signifies the total number of retained memory pieces up to time $t$. Each individual memory entry $m_i \in \mathcal{M}_t$ is formulated as a structured triplet:

\begin{equation}
m_i = \langle e_i, a_i, \tau_i \rangle
\end{equation}

where $e_i \in \mathbb{R}^d$ represents the contextual semantic embedding vector capturing the factual and conceptual information of the interaction. $a_i \in \mathbb{R}^k$ denotes the affective embedding vector projected into a $k$-dimensional continuous emotional space, such as the three-dimensional VAD space where $k=3$. $\tau_i \in \mathbb{R}^+$ signifies the temporal timestamp indicating the exact chronological time when the memory entry was instantiated.

\section{Methodology}
\label{sec:methodology}

\begin{figure*}[!htbp]
\centering
\includegraphics[width=0.95\textwidth]{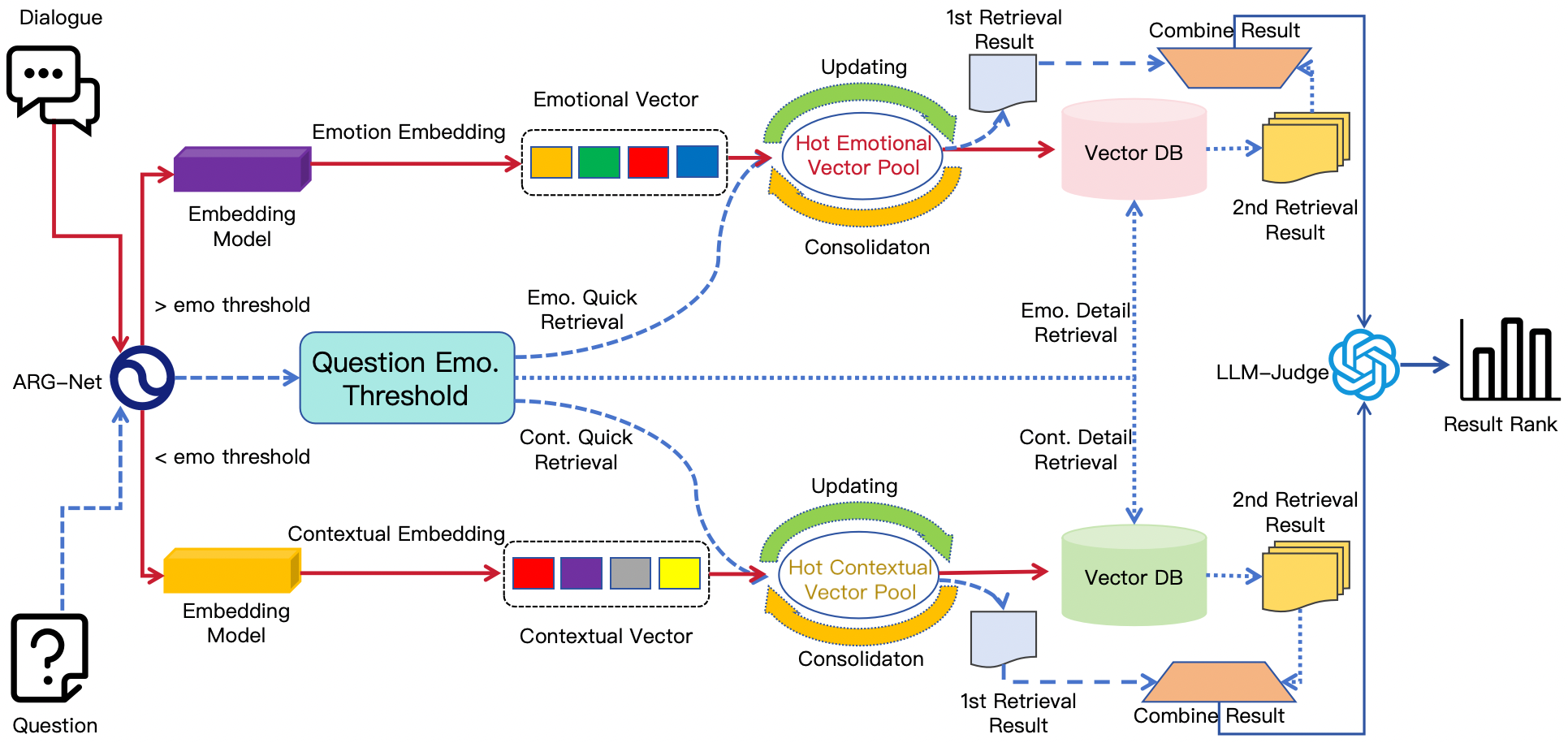} 
\caption{
An overview of the EMMA workflow. 
(1)\textbf{ARG-Net} includes an adaptive emotion threshold hyperparameter to automatically evaluate emotional intensity within a dialogue turn, thereby enabling emotion-aware encoding and retrieval routing. 
(2)\textbf{Dual-encoding router} separately processes and dynamically maintains emotional and contextual information, promptly migrating infrequently accessed data from the hot memory pool to the vector database based on capacity constraints. 
(3)\textbf{Hybrid Retrieval Pipeline} executes queries across both the dynamic hot memory pool and the vector database before merging and scoring the aggregated results via a large language model to generate the final ranked output.
}
\label{fig2}
\end{figure*}

In this section, we present a comprehensive overview of each module within our proposed EMMA framework. The overall architecture of the framework is depicted in Figure \ref{fig2}.

\subsection{Emotion-Disentangled Dual-Path Encoding}
\label{subsec:emo_dual_encoding}

To overcome the insufficiency of purely contextual retrieval in isolating precise emotional information, Our framework EMMA introduces an emotion-disentangled dual-path memory mechanism. This module projects user inputs simultaneously into a standard contextual space and an affective space, establishing a more psychologically aligned foundation for subsequent interactions.

\subsubsection{Vector Representation}
Given the input dialogue $x_t$ at time step $t$, we employ \texttt{BGE-large-en-v1.5} to encode the contextual semantic representation $e_t \in \mathbb{R}^d$, and \texttt{roberta-base-go\_emotions} to yield a probability distribution $\mathbf{p}_t=[p_1,\ldots,p_{28}]$ over GoEmotions categories. To construct a continuous affective representation, we map $\mathbf{p}_t$ onto predefined VAD prototypes $c_i=[V_i,A_i,D_i]\in\mathbb{R}^{3}$. Formally, the instantiated memory entry is formulated as:

\begin{equation}
    m_t=\langle e_t,a_t,\tau_t\rangle
\end{equation}

where $a_t=\sum_{i=1}^{28}p_i\,c_i \in \mathbb{R}^3$ represents the weighted affective vector in three-dimensional VAD space, and $\tau_t\in\mathbb{R}^{+}$ denotes the chronological timestamp.

\subsubsection{Initial Saliency Information Calculation}

To quantify the psychological impact of the current interaction, we formulate the initial saliency information $S_t^0$ as a weighted combination of emotional intensity and psychological surprise:

\begin{equation}
S_t^0 = \underbrace{\|a_t\|_2}_{\text{Intensity}} + \beta \cdot \underbrace{D_{\text{KL}}\big( \mathcal{P}(a_t) \parallel \mathcal{P}(\mathcal{H}_t) \big)}_{\text{Surprise}}
\end{equation}

where $\beta \geq 0$ is a weighting hyperparameter. To facilitate saliency estimation, we convert the continuous affective vector $a_t$ into a discrete probability distribution $\mathcal{P}(a_t)$ over a predefined emotion space, and define the core components as follows:

\begin{itemize}
    \item Intensity ($\|a_t\|_2$): Measures the overall magnitude of the user's affective state in the VAD space.
    \item Surprise ($D_{\text{KL}}(\cdot)$): Quantifies the relative entropy between the current affective distribution $\mathcal{P}(a_t)$ and the user's historical affective baseline $\mathcal{P}(\mathcal{H}_t)$, enabling the system to identify significant shifts in the user's emotional trajectory.
\end{itemize}

\subsection{Homeostatic Consolidation Engine}
\label{subsec:homeostatic_consolidation_engine}


Inspired by human memory mechanisms, we update, consolidate, and archive emotionally rich dialogue information. Specifically, we design a dynamic module to maintain the hot memory pool, periodically archiving low-frequency and obsolete information into a vector database.

\subsubsection{Attenuation Computation for Emotion Regulation}
The structural persistence of a memory entry is inherently governed by its initial saliency information. To capture the emotional anchor points within long-term, affect-enriched conversations, we employ a generalized logistic (Sigmoid) function to dynamically modulate the retention coefficient $\lambda(S_{\tau_i}^0)$ based on the corresponding instantiation information $S_{\tau_i}^0$:

\begin{equation}
\lambda(S_{\tau_i}^0) = \lambda_{\min} + \frac{\lambda_{\max} - \lambda_{\min}}{1 + e^{-\kappa (S_{\tau_i}^0 - \theta)}}
\end{equation}

where $\theta$ denotes the baseline emotional saliency threshold, and $\kappa$ scales the steepness of the logistic trajectory. 

\begin{itemize}
    \item Emotional Anchoring ($S_{\tau_i}^0 \gg \theta$): When the initial saliency far exceeds the threshold, $\lambda(S_{\tau_i}^0) \to \lambda_{\max}$. Under this condition, the memory decay rate approaches its minimum asymptote, establishing a phenomenon we term emotional anchoring, which ensures longevity.
    \item Rapid Forgetting ($S_{\tau_i}^0 \to 0$): Conversely, as the emotional saliency diminishes towards zero, $\lambda(S_{\tau_i}^0) \to \lambda_{\min}$, inducing rapid decay to prune trivial information.
\end{itemize}

\subsubsection{Dynamic Memory Decay and Homeostatic Regulation}
For any subsequent time step $t > \tau_i$, the residual saliency information $S_i(t)$ of an arbitrary memory entry $m_i \in \mathcal{M}_t$ undergoes an affect-modulated exponential decay parameterized by its invariant retention coefficient:

\begin{equation}
S_i(t) = S_{\tau_i}^0 \cdot \exp\left( - \frac{t - \tau_i}{\lambda(S_{\tau_i}^0)} \right)
\end{equation}

To prevent infinite memory expansion, the system maintains a strict upper bound $\Omega$ on the aggregate memory pool. Whenever the total memory capacity violates this constraint, such that $\sum_{m_i \in \mathcal{M}_t} S_i(t) > \Omega$, an offline consolidation process is triggered structurally. 

During this phase, the system invokes a memory extractor to iteratively remove fading memory entries whose residual information drops below a designated critical threshold $\epsilon$ and store them into the long-term database. These entries are further organized and consolidated into persistent memory representations, thereby restoring the hot memory pool $\mathcal{M}_t$ to a highly available state.

\subsection{Affect Driven Adaptive Retrieval}
\label{subsec:affective_aligned_adaptive_retrieval}
To enable accurate and efficient retrieval and reasoning for emotion-related queries, we propose a two-stage emotion-driven adaptive retrieval framework with a dynamic hot memory pool and a long-term memory repository. Retrieval results from both stages are merged and ranked to generate the final output.

\subsubsection{Pre-Retrieval Dynamic Query Dispatching}

In the pre-retrieval phase, the system extracts the query's affective vector $\mathbf{a}_q$ and performs dynamic routing based on its $\ell_2$-norm $\|\mathbf{a}_q\|_2$ against a threshold $\theta_{emo}$:
\begin{equation}
\text{Routing Path} = \begin{cases} 
\text{\textit{Affective Path}}, & \text{if } \|\mathbf{a}_q\|_2 > \theta_{emo} \\ 
\text{\textit{Contextual Path}}, & \text{if } \|\mathbf{a}_q\|_2 \le \theta_{emo} 
\end{cases}
\end{equation}

While the Affective Path executes full affective matching and information decay.

\subsubsection{Hot Memory Fast Recall}
The hot memory pool $\mathcal{M}_{\text{hot}}$ dynamically maintains recently active dialogue segments and memories with high remaining information retention, which features a localized data scale. Based on the routing decision, the system rapidly recalls a candidate subset $\mathcal{M}_{\text{cand\_hot}} = \text{Top-K}_{m_i \in \mathcal{M}_{\text{hot}}}(R_{\text{hot}}(m_i))$ from the hot memory pool. The recall function is formally defined as follows:

\begin{equation}
R_{\text{hot}}(m_i) = \left\{
\begin{aligned}
&\alpha_q \cdot \cos(\mathbf{e}_q, \mathbf{e}_i) + (1 - \alpha_q) \cdot \text{sim}(\mathbf{a}_q, \mathbf{a}_i) \cdot \overline{S}_i(t) \\
&\cos(\mathbf{e}_q, \mathbf{e}_i), \quad \textit{Contextual Path}
\end{aligned}
\right.
\end{equation}

\begin{itemize}
    \item Adaptive Damping Weight: $\alpha_q = \alpha_{\text{min}} + (1 - \alpha_{\text{min}}) \cdot \exp(-\gamma \cdot \|\mathbf{a}_q\|_2)$. This mechanism dynamically balances the relative contributions of contextual and affective components. Even in highly emotional contexts where $\|\mathbf{a}_q\|_2 \to \infty$, the system guarantees a minimum baseline contextual weight $\alpha_{\text{min}}$, ensuring the retrieved context remains strictly anchored to the current topic and effectively preventing semantic drift. Here, $\text{sim}(\mathbf{a}_q, \mathbf{a}_i)$ denotes the similarity measure between affective vector.
    \item Information Normalization: $\overline{S}_i(t) = \frac{S_i(t)}{\max_{m_j \in \mathcal{M}_{\text{hot}}} S_j(t)}$, which linearly maps the residual emotional salience information after dynamic decay into the range of $[0, 1]$, enabling cross-modal alignment with the contextual space under a unified metric scale.
\end{itemize}

\subsubsection{Database Detailed Retrieval}
To ensure retrieval completeness, the system performs a second-stage retrieval only when the results from the hot memory pool $\mathcal{M}_{\text{cand\_hot}}$ are insufficient to satisfy the query $q$. Otherwise, the second stage is skipped. When additional retrieval is required, a deep search is conducted over the vector database $\mathcal{M}_{\text{db}}$. Since the retrieval channel has already been determined before retrieval begins, the corresponding candidate vector database $\mathcal{M}_{\text{cand\_db}}$ can be selected directly, enabling efficient retrieval.

\subsection{Result Merging and Reranking}

The retrieved subsets are merged and deduplicated to form a unified candidate pool, $\mathcal{M}_{\text{merge}}=\mathcal{M}_{\text{cand\_hot}} \cup \mathcal{M}_{\text{cand\_db}}$.
The merged candidate pool $\mathcal{M}_{\text{merge}}$ is then passed to the large language model (LLM), which performs end-to-end ranking according to the proposed scoring function $\mathcal{R}$. The final candidate subset $\mathcal{M}_{\text{final}}$ is defined as follows:

\begin{equation}
\mathcal{M}_{\text{final}} = \operatorname{Top-}N_{\mathcal{M}_{\text{merge}}} \Big( \text{LLM\_Score}(m_i \mid q, \mathcal{R}) \Big)
\end{equation}

\subsection{Hyperparameter Optimization via RL}
\label{subsec:hyper_parameter_optimize}

In order to effectively navigate and calibrate the hyperparameter space of our framework, we develop a meta-learning network, termed ARG-Net, tasked with dynamic hyperparameter optimization. In this section, we present the implementation details of this approach.

\subsubsection{Algorithmic Framework Overview}

The framework comprises two collaborative layers: an outer PPO-based optimization loop (\texttt{Algorithm~\ref{alg:rl_optimization_main}}) and an inner stateful memory interaction process (\texttt{Algorithm~\ref{alg:memory_step_execution}}).

Algorithm~\ref{alg:rl_optimization_main} defines the outer training loop. It iterates over training dialogues to collect interaction trajectories and, after each epoch, computes generalized advantage estimation (GAE) to perform mini-batch updates for the policy $\pi_\phi$ and value network $V_\psi$.
Algorithm~\ref{alg:memory_step_execution} defines the process step at each dialogue turn. Given the current state $s_t$, the policy generates adaptive hyperparameters $\boldsymbol{\theta}_t$, controlling emotional encoding, affective decay, homeostatic consolidation, and affect-gated retrieval. The resulting memory behavior is evaluated by a multi-objective reward $R_t$, providing feedback for policy optimization.

\begin{algorithm}[t]
\caption{Hyperparameter Optimization for ARG-Net}
\label{alg:rl_optimization_main}
\begin{algorithmic}[1]

\Statex \textbf{Input:} Training Dialogue Dataset $\mathcal{D}$, Policy Network $\pi_\phi$, Value Network $V_\psi$, Reward Weights $\mathbf{w}$
\Statex \textbf{Output:} Optimized Parameter Gating Policy $\pi_{\phi^*}$
\nopagebreak\vspace{0.3ex}\hrule\vspace{0.5ex}

\State Initialize networks $\phi$ and $\psi$, Replay Buffer $\mathcal{B} \leftarrow \emptyset$
\For{each training epoch $e = 1, 2, \dots, E$}
    \State $\mathcal{B} \leftarrow \emptyset$ \Comment{Clear on-policy buffer at start of epoch}
    \For{each dialogue sequence $\mathcal{S} \in \mathcal{D}$}
        \State $\mathcal{M} \leftarrow \emptyset$, $\mathcal{H}_1 \leftarrow \text{Init-Baseline}()$
        \For{each conversation step $t = 1, 2, \dots, T$}
            \State $\mathcal{M}, \mathcal{H}_{t+1}, s_t, \boldsymbol{\theta}_t, \log \pi_t, v_t, R_t \leftarrow$ \texttt{Algo.\ref{alg:memory_step_execution}}
            \State Record $\langle s_t, \boldsymbol{\theta}_t, \log \pi_t, v_t, R_t \rangle$ into Buffer $\mathcal{B}$
        \EndFor
    \EndFor
    
    \State Compute Advantage Estimates $\hat{A}_t \leftarrow \text{GAE}(\mathcal{B} \mid V_\psi)$ 
    
    \For{each optimization mini-batch $b \subseteq \mathcal{B}$} 
        \State $\mathcal{L}_{\text{CLIP}}(\phi) \leftarrow \mathbb{E}_{b} [ \min(r_t(b)\hat{A}_t(b), \text{clip}(r_t(b), 1-\epsilon, 1+\epsilon)\hat{A}_t(b)) ]$
        \State $\phi \leftarrow \phi + \eta_\phi \nabla_\phi \mathcal{L}_{\text{CLIP}}(\phi)$ \Comment{Policy update}
        \State $\psi \leftarrow \arg\min_\psi \mathbb{E}_{b} [ (V_\psi(s_t) - R_t)^2 ]$ 
    \EndFor
\EndFor
\State \Return $\pi_{\phi^*}$

\end{algorithmic}
\end{algorithm}

\begin{algorithm}[!htbp]
\caption{Inner Stateful Memory Interaction}
\label{alg:memory_step_execution}
\begin{algorithmic}[1]

\Statex \textbf{Input:} Active Memory Pool $\mathcal{M}$, History Baseline $\mathcal{H}_t$, Current Input $x_t$, Policy $\pi_\phi$, Value Net $V_\psi$, Weights $\mathbf{w}$
\Statex \textbf{Output:} Updated Pool $\mathcal{M}$, Next Baseline $\mathcal{H}_{t+1}$, State $s_t$, Action $\boldsymbol{\theta}_t$, Log-Prob $\log \pi_t$, Value $v_t$, Reward $R_t$
\nopagebreak\vspace{0.3ex}\hrule\vspace{0.5ex}

\State $e_t, a_t \leftarrow \text{Emo-Dual-Encode}(x_t, \mathcal{H}_t)$
\State $s_t \leftarrow \text{Construct-State}(e_t, a_t, \mathcal{M}, \mathcal{H}_t)$ 
\State $\boldsymbol{\theta}_t \sim \pi_\phi(\cdot \mid s_t)$, $\log \pi_t \leftarrow \log \pi_\phi(\boldsymbol{\theta}_t \mid s_t)$, $v_t \leftarrow V_\psi(s_t)$ 
\State $\boldsymbol{\theta}_t \leftarrow \text{Project-to-Bounds}(\boldsymbol{\theta}_t)$
\State Unpack $\boldsymbol{\theta}_t \rightarrow \{\beta, \lambda_{\min}, \lambda_{\max}, \theta, \kappa, \Omega, \theta_{emo}, \alpha_{\min}, \gamma\}$

\State $S_t^0 \leftarrow \text{Compute-Initial-Info}(a_t, \mathcal{H}_t, \beta)$
\State $\lambda_t \leftarrow \text{Compute-Half-Life}(S_t^0, \lambda_{\min}, \lambda_{\max}, \theta, \kappa)$

\For{each $m_i = \langle e_i, a_i, \tau_i, S_i^0, \lambda_i \rangle \in \mathcal{M}$} 
    \State $\Delta \tau \leftarrow t - \tau_i$, $S_i(t) \leftarrow S_i^0 \cdot \exp( - \Delta \tau / \lambda_i )$ 
\EndFor

\State $\mathcal{M}_{\text{retrieved}} \leftarrow \text{Affect-Gated-Retrieve}(\mathcal{M}, x_t, \theta_{emo}, \alpha_{\min}, \gamma)$ 

\If{$\sum_{m_i \in \mathcal{M}} S_i(t) > \Omega$} 
    \State $\mathcal{M} \leftarrow \text{Offline-Consolidate}(\mathcal{M})$
\EndIf
\State $\mathcal{M} \leftarrow \mathcal{M} \cup \{ \langle e_t, a_t, t, S_t^0, \lambda_t \rangle \}$

\State $\text{Gain}_t \leftarrow w_1 \text{AAS}_t + w_2 \text{LTC}_t + w_3 \text{AHR}_t$
\State $R_t \leftarrow \text{Gain}_t - w_4 \text{Cost}_t$ \Comment{S.t. $\sum_{i=1}^4 w_i = 1$}
\State $\mathcal{H}_{t+1} \leftarrow \text{Update-Baseline}(\mathcal{H}_t, x_t)$

\State \Return $\mathcal{M}, \mathcal{H}_{t+1}, s_t, \boldsymbol{\theta}_t, \log \pi_t, v_t, R_t$

\end{algorithmic}
\end{algorithm}

\subsubsection{Complexity Analysis.}

Let $E$, $|\mathcal{D}|$, $T$, and $|\mathcal{M}_{\max}|$ denote the number of training epochs, dialogue sequences, maximum conversation length, and maximum active memory size, respectively.

\textbf{Time Complexity.} The overall training complexity is

\begin{equation}
\mathcal{O}\!\left(
E \cdot |\mathcal{D}| \cdot T \cdot
(C_{\text{enc}} + C_{\text{fwd}} + C_{\text{bwd}} + |\mathcal{M}_{\max}|)
\right),
\end{equation}

where $C_{\text{enc}}$, $C_{\text{fwd}}$, and $C_{\text{bwd}}$ denote the encoding, forward, and backpropagation costs, respectively. Since $|\mathcal{M}_{\max}| \ll C_{\text{enc}}$ in practice, the additional overhead of the stateful memory module is negligible.

\textbf{Space Complexity.} The overall space complexity is

\begin{equation}
\mathcal{O}\!\left(
|\mathcal{D}| \cdot T \cdot d_s +
|\mathcal{M}_{\max}| \cdot d_m +
|\phi| + |\psi|
\right),
\end{equation}

where $d_s$ and $d_m$ denote the dimensions of the state vector and memory tuple, while $|\phi|$ and $|\psi|$ are the parameters of the policy and value networks. As the replay buffer is refreshed after each epoch, the memory footprint remains bounded during training.

\section{Experiments}

\subsection{Experiment Setup}

\subsubsection{Datasets} 

For ARG-Net training, we combine emotional dialogue datasets, including ESConv~\cite{liu-etal-2021-towards}, MELD~\cite{poria2019meld}, and DailyDialog~\cite{li-etal-2017-dailydialog}, with non-emotional dialogue datasets, including LoCoMo~\cite{maharana2024evaluating}, LongMemEval~\cite{wu2024longmemeval}, and PersonaMemV2~\cite{jiang2025personamem}, to ensure balanced training. We evaluate our framework EMMA on the emotion-rich long-term conversation datasets EvoEmo~\cite{chen2026memeval} and HLME~\cite{liu2026mememo}.

\subsubsection{Evaluation Metrics}

To evaluate our proposed framework EMMA, we adopt four evaluation dimensions: Emotional Recall ($\mathit{ER}$ \& $\mathit{MRR}$) for affective memory retrieval accuracy, Affective Alignment Score ($\mathit{AAS}$) for emotional alignment, empathy, and profile consistency, Long-term Consistency ($\mathit{LTC}$) for memory consistency across extended interactions, and Anti-Hallucination Rate ($\mathit{AHR}$) for robustness against emotion-related memory hallucinations.

\subsubsection{Baseline Methods}
We compare EMMA with three categories of baselines: (1) backbone LLMs, including GPT-4o-mini, GPT-5-mini, DeepSeek-V3.2, DeepSeek-R1, Kimi-K2.6, GLM-5, GLM-5.1, and Qwen3-235B, (2) RAG-based methods, including Vanilla RAG, HybridRAG~\cite{sarmah2024hybridrag}, and EmotionalRAG~\cite{huang2024emotional} with four retrieval variants (C-A, C-M, S-S, and S-E), and (3) representative memory systems, including Zep~\cite{rasmussen2025zep}, Mirix~\cite{wang2025mirix}, Mem0~\cite{chhikara2025mem0}, Letta~\cite{packer2023memgpt}, Supermemory~\cite{supermemory}, and MemOS~\cite{li2025memos}.

\subsubsection{Training Details and Optimization Convergence}

ARG-Net is trained via PPO using the AdamW optimizer with a learning rate of $1\times10^{-4}$, a micro-batch size of $8$, gradient accumulation of $16$, and $60$ training iterations, alongside an RL discount factor of $\gamma_{RL}=0.98$ with adaptive action variance decay. 
Through RL-based meta-optimization, ARG-Net converges to a deterministic, globally optimal hyperparameter configuration that eliminates inference-time policy overhead. 
Crucially, memory consolidation parameters are defined by dialogue turns instead of message or token counts to ensure adaptive cross-dataset stability and prevent memory overflow.
The converged values are: $\beta=1.0$, $\lambda_{\min}=2.0$(turns), $\lambda_{\max}=200.0$(turns), $\theta=2.0$, $\kappa=1.5$, $\Omega=50.0$, $\theta_{emo}=0.53$, $\alpha_{\min}=0.3$, and $\gamma=1.0$.

\subsection{Main Results and Analysis}
Table~\ref{tab:stacked_four_datasets} summarizes the performance of EMMA and the baseline methods on EvoEmo and HLME. The following subsections analyze the results from multiple perspectives.

\begin{table*}[!htbp]
\centering
\caption{
Performance results across two datasets. Values are reported in percentage (\%) with standard deviation ($\pm$SD), AAS is 5-point scale. $\uparrow$ indicates higher is better. \textbf{Bold} and \underline{Underline} denote the \textbf{best} and \underline{worst} results within each section, respectively.
}
\label{tab:stacked_four_datasets} 
\setlength{\tabcolsep}{4.5pt}
\resizebox{\textwidth}{!}{%
\begin{tabular}{c ccccc | ccccc}
\toprule
 & \multicolumn{5}{c}{EvoEmo} & \multicolumn{5}{c}{HLME} \\
\cmidrule(r){2-6} \cmidrule(l){7-11}
Models / Method & ER(\%)$\uparrow$ & MRR(\%)$\uparrow$ & AAS(5)$\uparrow$ & LTC(\%)$\uparrow$ & AHR(\%)$\uparrow$ & ER(\%)$\uparrow$ & MRR(\%)$\uparrow$ & AAS(5)$\uparrow$ & LTC(\%)$\uparrow$ & AHR(\%)$\uparrow$ \\
\midrule
GPT-4o-mini   
& \underline{13.85$\pm$0.32} & \underline{8.92$\pm$0.21} & \underline{2.35$\pm$0.04} & \underline{20.25$\pm$0.32} & \underline{22.67$\pm$0.35} 
& \underline{48.25$\pm$0.35} & \underline{42.42$\pm$0.28} & \underline{2.14$\pm$0.03} & \underline{51.25$\pm$0.34} & \underline{18.97$\pm$0.41} \\

GPT-5-mini    
& 16.42$\pm$0.27 & 10.76$\pm$0.18 & 3.16$\pm$0.05 & 25.31$\pm$0.33 & 42.59$\pm$0.21 
& 54.45$\pm$0.34 & 48.85$\pm$0.24 & 2.63$\pm$0.03 & 56.65$\pm$0.32 & 28.87$\pm$0.17 \\

Deepseek-V3.2  
& 15.83$\pm$0.31 & 10.21$\pm$0.23 & 2.78$\pm$0.02 & 24.47$\pm$0.34 & 26.41$\pm$0.38 
& 51.84$\pm$0.35 & 46.60$\pm$0.25 & 2.49$\pm$0.04 & 54.71$\pm$0.33 & 22.53$\pm$0.42 \\

Deepseek-R1    
& \textbf{17.21$\pm$0.25} & \textbf{11.34$\pm$0.16} & 3.12$\pm$0.05 & 26.65$\pm$0.36 & 38.88$\pm$0.29 
& \textbf{58.12$\pm$0.33} & \textbf{55.38$\pm$0.21} & 2.97$\pm$0.04 & \textbf{65.93$\pm$0.35} & 35.54$\pm$0.33 \\

Kimi-k2.6     
& 15.46$\pm$0.34 & 10.02$\pm$0.22 & 2.65$\pm$0.03 & 21.80$\pm$0.27 & 25.25$\pm$0.44 
& 50.08$\pm$0.34 & 45.92$\pm$0.26 & 2.38$\pm$0.02 & 52.84$\pm$0.36 & 27.32$\pm$0.25 \\

Qwen3-235B   
& 16.08$\pm$0.28 & 10.47$\pm$0.20 & 2.86$\pm$0.04 & 23.44$\pm$0.35 & 34.76$\pm$0.31 
& 53.18$\pm$0.35 & 47.15$\pm$0.23 & 2.58$\pm$0.03 & 55.04$\pm$0.29 & 29.29$\pm$0.37 \\

GLM-5        
& 16.21$\pm$0.26 & 10.68$\pm$0.19 & 3.35$\pm$0.06 & 25.86$\pm$0.34 & 48.91$\pm$0.24 
& 52.97$\pm$0.36 & 46.80$\pm$0.25 & 2.72$\pm$0.04 & 57.85$\pm$0.31 & 33.99$\pm$0.28 \\

GLM-5.1    
& 16.85$\pm$0.24 & 11.02$\pm$0.17 & \textbf{3.67$\pm$0.05} & \textbf{27.49$\pm$0.37} & \textbf{52.34$\pm$0.22} 
& 56.76$\pm$0.34 & 51.12$\pm$0.22 & \textbf{3.12$\pm$0.03} & 62.94$\pm$0.34 & \textbf{42.86$\pm$0.26} \\

\midrule
Vanilla RAG  
& \underline{8.20$\pm$0.35} & \underline{5.15$\pm$0.28} & \underline{1.98$\pm$0.04} & \underline{11.25$\pm$0.34} & \underline{14.35$\pm$0.38} 
& \underline{32.15$\pm$0.41} & \underline{21.20$\pm$0.35} & \underline{1.95$\pm$0.04} & \underline{28.40$\pm$0.35} & \underline{9.82$\pm$0.35} \\

HybridRAG   
& 12.75$\pm$0.39 & 8.26$\pm$0.28 & 2.11$\pm$0.03 & 14.85$\pm$0.42 & \textbf{22.10$\pm$0.31} 
& 39.16$\pm$0.35 & 29.20$\pm$0.27 & 2.03$\pm$0.04 & 34.05$\pm$0.38 & 17.44$\pm$0.41 \\

EmoRAG(CA)   
& 12.11$\pm$0.33 & 7.10$\pm$0.22 & 2.38$\pm$0.03 & 15.02$\pm$0.35 & 19.56$\pm$0.46 
& 38.85$\pm$0.34 & 26.99$\pm$0.31 & 2.28$\pm$0.05 & 33.62$\pm$0.32 & 15.54$\pm$0.43 \\

EmoRAG(CM)   
& \textbf{13.31$\pm$0.36} & \textbf{8.72$\pm$0.25} & 2.47$\pm$0.04 & \textbf{16.91$\pm$0.33} & 21.04$\pm$0.37 
& 41.08$\pm$0.35 & 30.32$\pm$0.34 & 2.35$\pm$0.04 & 36.47$\pm$0.33 & 18.23$\pm$0.39 \\

EmoRAG(SS)   
& 10.55$\pm$0.41 & 6.65$\pm$0.27 & \textbf{2.29$\pm$0.05} & 13.65$\pm$0.34 & 17.14$\pm$0.32 
& \textbf{43.77$\pm$0.34} & \textbf{32.11$\pm$0.29} & \textbf{2.43$\pm$0.03} & \textbf{38.66$\pm$0.37} & \textbf{20.23$\pm$0.36} \\

EmoRAG(SE)   
& 9.39$\pm$0.43 & 5.85$\pm$0.31 & 2.18$\pm$0.04 & 12.30$\pm$0.33 & 15.73$\pm$0.40 
& 35.38$\pm$0.33 & 23.06$\pm$0.28 & 2.12$\pm$0.03 & 30.85$\pm$0.34 & 10.77$\pm$0.45 \\

\midrule
Zep          
& \underline{16.29$\pm$0.37} & 12.37$\pm$0.24 & 2.62$\pm$0.04 & 63.53$\pm$0.43 & 17.19$\pm$0.46 
& 71.31$\pm$0.42 & 24.53$\pm$0.35 & 3.45$\pm$0.05 & 55.77$\pm$0.28 & 42.69$\pm$0.32 \\

Letta        
& 18.18$\pm$0.34 & 11.11$\pm$0.26 & \textbf{3.32$\pm$0.05} & \textbf{72.94$\pm$0.31} & \textbf{59.89$\pm$0.24} 
& \textbf{81.46$\pm$0.29} & \textbf{77.58$\pm$0.25} & \textbf{3.87$\pm$0.04} & \textbf{70.38$\pm$0.33} & \textbf{77.69$\pm$0.21} \\

Mem0         
& 18.18$\pm$0.39 & 9.91$\pm$0.28 & 2.66$\pm$0.03 & 42.62$\pm$0.45 & 17.65$\pm$0.41 
& \underline{61.54$\pm$0.36} & \underline{17.46$\pm$0.44} & \underline{2.30$\pm$0.03} & \underline{18.85$\pm$0.37} & \underline{16.81$\pm$0.48} \\

MemOS        
& 17.65$\pm$0.35 & \underline{7.73$\pm$0.32} & 3.28$\pm$0.04 & 57.59$\pm$0.38 & 50.80$\pm$0.27 
& 78.62$\pm$0.22 & 64.49$\pm$0.31 & 3.64$\pm$0.05 & 65.38$\pm$0.34 & 71.54$\pm$0.23 \\

Mirix        
& \textbf{28.24$\pm$0.29} & \textbf{32.26$\pm$0.06} & 2.87$\pm$0.04 & 48.39$\pm$0.36 & 15.54$\pm$0.47 
& 68.77$\pm$0.38 & 48.25$\pm$0.26 & 3.38$\pm$0.04 & 50.38$\pm$0.30 & 42.02$\pm$0.35 \\

Supermemory  
& 22.62$\pm$0.33 & 20.58$\pm$0.34 & \underline{2.49$\pm$0.03} & \underline{39.91$\pm$0.44} & \underline{14.93$\pm$0.45} 
& 64.46$\pm$0.32 & 48.23$\pm$0.29 & 3.46$\pm$0.04 & 48.45$\pm$0.36 & 37.69$\pm$0.39 \\

\midrule
\rowcolor{lightblue}
\textbf{EMMA (Ours)} &
\textbf{58.42$\pm$0.28} &
\textbf{49.37$\pm$0.25} &
\textbf{4.56$\pm$0.04} &
\textbf{85.84$\pm$0.32} &
\textbf{68.38$\pm$0.31} &

\textbf{90.63$\pm$0.26} &
\textbf{88.85$\pm$0.24} &
\textbf{4.61$\pm$0.03} &
\textbf{90.38$\pm$0.29} &
\textbf{79.62$\pm$0.34} \\

\bottomrule
\end{tabular}%
}
\end{table*}


\subsubsection{Comparison with Vanilla LLMs}
Although advanced LLMs such as GPT-5-mini possess strong in-context reasoning capabilities, their performance degrades under long, noisy conversations due to context window limitations, where GPT-4o-mini reaches an LTC of only 20.25\% on EvoEmo. This observation indicates that finite context windows prevent reliable access to emotional history, whereas EMMA achieves 85.84\% LTC, maintaining far better long-term consistency.

\subsubsection{Comparison with RAG-based Methods}
Compared with vanilla LLMs, external retrieval in RAG-based methods provides limited help in tracking long-term emotion, where Vanilla RAG gets an LTC of only 11.25\% on EvoEmo. Indiscriminate retrieval fails to adapt to changing intentions, yielding poor AAS scores. In contrast, EMMA distinguishes emotional dialogue during retrieval, achieving 85.84\% LTC on EvoEmo and superior consistency.

\subsubsection{Comparison with Memory Systems}

Existing memory systems have complementary strengths but lack emotion awareness. While Mirix and Mem0 improve memory organization, they achieve limited performance, with Mem0 reaching an AAS of only 2.30 on HLME due to missing affective modeling. By jointly optimizing emotion-aware retrieval and dynamic mechanisms, EMMA reaches 4.61 AAS on HLME, outperforming all existing memory systems.

\subsubsection{Cross-Dataset Robustness}

To evaluate the robustness of EMMA, we conducted experiments on two emotion-centric dialogue datasets, EvoEmo and HLME. Although the absolute performance differs across datasets and evaluation metrics, the comparative results remain consistent across baseline methods. EMMA consistently outperforms competing approaches on both benchmarks, demonstrating its robustness across different emotional dialogue datasets.

Overall, EMMA consistently outperforms all competing methods across multiple evaluation metrics for long-term emotional dialogue processing and retrieval-based reasoning. These results demonstrate the effectiveness, stability, and robustness of the proposed approach.

\subsection{Efficiency and Threshold Analysis}

In this section, we analyze EMMA by evaluating efficiency and investigating the impact of key threshold parameters.

\begin{table}[!htbp]
\centering
\caption{
Efficiency comparison of different methods across conversation turns.
Values indicate total execution time (s).
}
\label{tab:efficiency_analysis}
\setlength{\tabcolsep}{5pt}
\resizebox{\columnwidth}{!}{%
\begin{tabular}{c cccccccc}
\toprule
\textbf{Method}
& 10 & 20 & 50 & 100 & 200 & 500 & 1000 & 2000 \\
\midrule
gpt4omini        
& 12.41 & 24.56 & 61.83 & 123.74 & 249.65 & 641.37 & 1298.42 & 2594.86 \\
gpt5mini         
& 13.02 & 25.94 & 65.17 & 131.85 & 263.72 & 668.45 & 1352.36 & 2701.74 \\
deepskv3.2      
& 11.84 & 23.62 & 59.71 & 119.26 & 239.84 & 612.57 & 1245.91 & 2492.73 \\
deepskr1 
& 13.75 & 27.43 & 69.54 & 139.88 & 281.63 & 720.45 & 1458.76 & 2916.83 \\
qwen3235b    
& 14.21 & 28.17 & 71.36 & 143.26 & 286.92 & 733.81 & 1481.52 & 2964.27 \\
kimi-k2.6          
& 13.46 & 26.72 & 67.84 & 136.52 & 274.31 & 701.28 & 1419.84 & 2837.65 \\
glm-5              
& 12.93 & 25.68 & 64.92 & 130.21 & 261.45 & 670.19 & 1356.74 & 2718.35 \\
\midrule
VanillaRAG        
& 28.64 & 58.91 & 151.72 & 310.48 & 635.92 & 1657.34 & 3389.65 & 6824.37 \\
HybridRAG         
& 24.35 & 49.76 & 128.45 & 261.74 & 534.61 & 1382.45 & 2827.16 & 5681.42 \\
EmoRAG 
& 26.72 & 54.83 & 141.36 & 287.62 & 587.45 & 1521.64 & 3104.72 & 6248.37 \\
\midrule
Mirix              
& 18.42 & 36.91 & 91.37 & 181.65 & 364.82 & 921.54 & 1846.27 & 3687.42 \\
MemOS              
& 16.21 & 31.74 & 78.35 & 155.62 & 309.54 & 769.82 & 1547.21 & 3086.45 \\
Supermemory        
& 17.03 & 33.45 & 82.74 & 165.31 & 330.82 & 824.75 & 1659.43 & 3315.62 \\
Letta      
& 15.86 & 30.31 & 74.46 & 146.87 & 288.54 & 713.51 & 1432.54 & 2836.18 \\
Zep                
& 17.62 & 34.87 & 86.92 & 172.53 & 345.18 & 861.42 & 1731.85 & 3464.73 \\
Mem0               
& 16.84 & 33.21 & 81.63 & 161.74 & 322.45 & 801.37 & 1612.84 & 3228.57 \\
\midrule
\rowcolor{lightblue} 
\textbf{EMMA(Ours)}            
& \textbf{9.72} & \textbf{18.45} & \textbf{43.86} & \textbf{82.94} & \textbf{159.63} & \textbf{382.74} & \textbf{748.35} & \textbf{1465.27} \\
\bottomrule
\end{tabular}%
}
\end{table}

\subsubsection{Efficiency Analysis}

The experimental results are shown in Table~\ref{tab:efficiency_analysis}.
Vanilla LLMs process long inputs through chunking or truncation due to context limitations, achieving lower execution latency than RAG methods that require exhaustive retrieval over the memory repository. Memory systems further reduce overhead through information compression and consolidation, improving efficiency with a slight trade-off in retrieval accuracy.
EMMA adopts a two-stage retrieval strategy that prioritizes the hot memory pool and accesses long-term memory only when necessary, substantially reducing retrieval overhead and achieving the lowest execution time among all methods.

\subsubsection{Emotional Threshold Analysis}

\begin{figure}[!htbp]
\centering
\includegraphics[width=0.95\columnwidth]{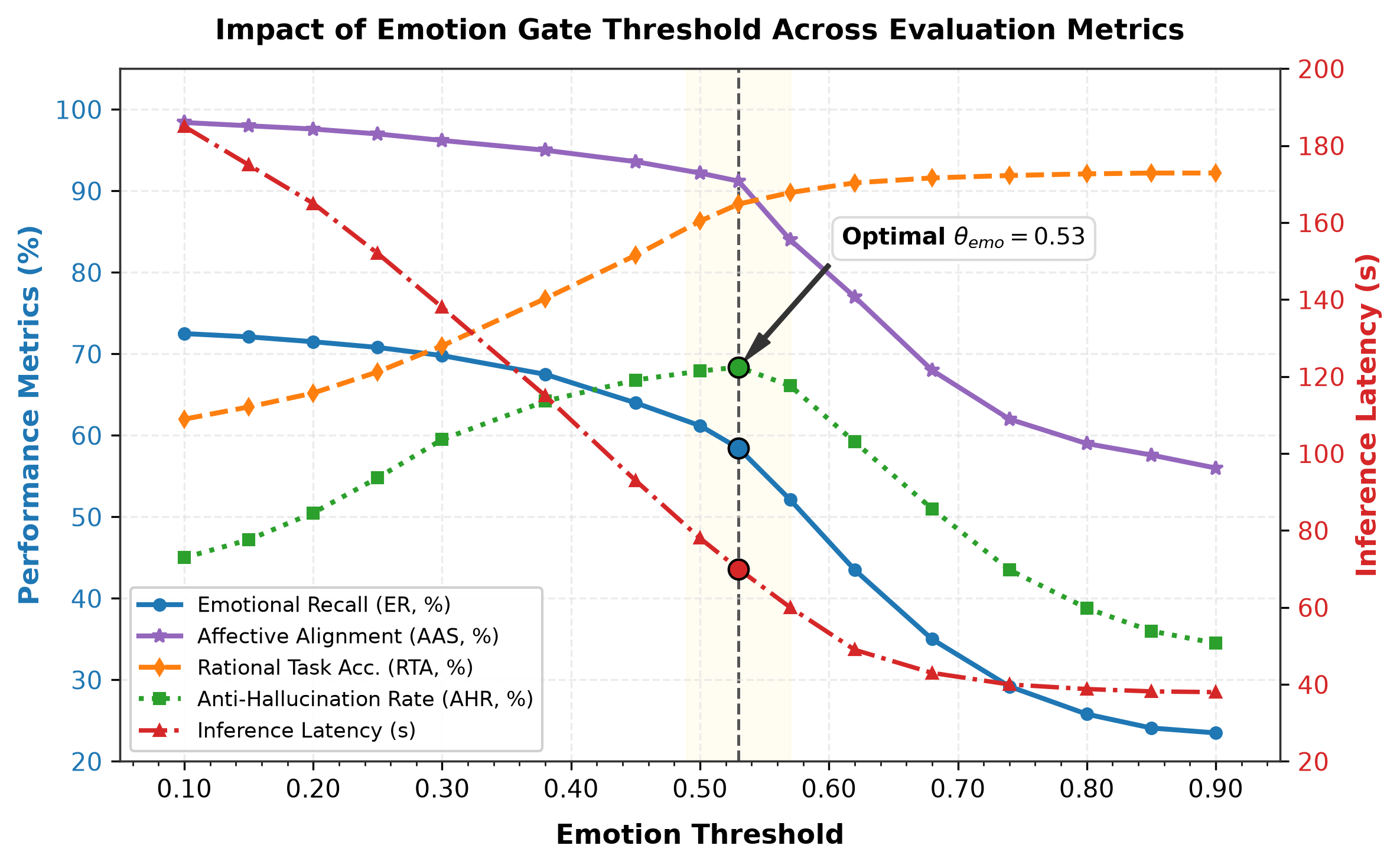}
\caption{
Emotion activation threshold on evaluation metrics.
}
\label{fig:fig_hyperparameter}
\end{figure}

The impact of the emotion activation threshold $\theta_{emo}$ across evaluation metrics is shown in Figure~\ref{fig:fig_hyperparameter}, where AAS is converted to a percentage scale for direct visual comparison. As $\theta_{emo}$ increases, RTA steadily improves by filtering unnecessary emotional noise, whereas ER and AAS gradually decline. AHR achieves its peak performance at $\theta_{emo}=0.53$, highlighting the optimal balance between affective memory preservation and retrieval stability. Consequently, EMMA sets $\theta_{emo}=0.53$ as the default configuration, ensuring a strong trade-off among accuracy, consistency, and efficiency.

\subsection{Ablation Study}
To evaluate the contribution of each core component, we conduct four ablation studies in Table~\ref{tab:stacked_ablation_results} and analyze the impact of each component in the following.

\begin{table}[!htbp]
\centering
\caption{
Ablation results across two datasets (\%). 
\textbf{Bold} and \underline{Underline} denote the \textbf{best} and \underline{worst} results within each metric, respectively. (\textit{w/o} AG: Affective Gating; \textit{w/o} PS: Personal Surprise; \textit{w/o} HM: Homeostatic Mechanism; \textit{w/o} ND: Nonlinear Decay.) 
AAS is reported on a 5-point Likert scale.
}
\label{tab:stacked_ablation_results}
\setlength{\tabcolsep}{8pt}
\resizebox{\columnwidth}{!}{%
\begin{tabular}{c ccccc}
\toprule
Variant & ER(\%) $\uparrow$ & MRR(\%) $\uparrow$ & AAS(5) $\uparrow$ & LTC(\%) $\uparrow$ & AHR(\%) $\uparrow$ \\
\midrule
\multicolumn{6}{c}{\textbf{EvoEmo}} \\
\midrule
\textit{w/o} AG     & 48.25$\pm$0.12 & 41.10$\pm$0.15 & \underline{3.12$\pm$0.06} & 81.45$\pm$0.08 & 52.45$\pm$0.28 \\
\textit{w/o} PS     & \underline{36.80$\pm$0.22} & \underline{28.45$\pm$0.19} & 3.95$\pm$0.05 & 83.20$\pm$0.06 & 64.10$\pm$0.25 \\
\textit{w/o} HM     & 53.10$\pm$0.18 & 45.60$\pm$0.14 & 4.28$\pm$0.04 & 74.35$\pm$0.21 & \underline{41.20$\pm$0.33} \\
\textit{w/o} ND     & 41.50$\pm$0.25 & 36.80$\pm$0.18 & 4.15$\pm$0.05 & \underline{62.80$\pm$0.29} & 60.15$\pm$0.27 \\
\midrule
\rowcolor{lightblue} 
\textbf{EMMA} & \textbf{58.42$\pm$0.28} & \textbf{49.37$\pm$0.25} & \textbf{4.56$\pm$0.04} & \textbf{85.84$\pm$0.32} & \textbf{68.38$\pm$0.31} \\
\midrule
\multicolumn{6}{c}{\textbf{HLME}} \\
\midrule
\textit{w/o} AG     & 87.20$\pm$0.15 & 84.50$\pm$0.12 & \underline{3.05$\pm$0.05} & 88.50$\pm$0.07 & 61.30$\pm$0.28 \\
\textit{w/o} PS     & \underline{82.10$\pm$0.22} & \underline{78.80$\pm$0.18} & 4.12$\pm$0.04 & 89.10$\pm$0.06 & 75.80$\pm$0.25 \\
\textit{w/o} HM     & 88.60$\pm$0.11 & 86.20$\pm$0.10 & 4.35$\pm$0.04 & 76.20$\pm$0.21 & \underline{52.10$\pm$0.32} \\
\textit{w/o} ND     & 83.50$\pm$0.18 & 80.90$\pm$0.15 & 4.20$\pm$0.05 & \underline{65.40$\pm$0.28} & 71.50$\pm$0.27 \\
\midrule
\rowcolor{lightblue} 
\textbf{EMMA} & \textbf{90.63$\pm$0.26} & \textbf{88.85$\pm$0.24} & \textbf{4.61$\pm$0.03} & \textbf{90.38$\pm$0.29} & \textbf{79.62$\pm$0.34} \\
\bottomrule
\end{tabular}%
}
\end{table}

\subsubsection{Impact of Affective Gating \& Personal Surprise}

Removing Affective Gating causes AAS to drop sharply to 3.05, indicating that semantic-only retrieval fails to capture emotional alignment. Stripping Personal Surprise encoding leads to the largest decline in ER down to 36.80\%, alongside lower AAS scores. These results demonstrate that Affective Gating is essential for fine-grained emotional alignment during retrieval, while Personal Surprise effectively captures emotionally salient dialogue events to enable accurate long-term affective retrieval.

\subsubsection{Impact of Homeostatic Mechanism \& Nonlinear Decay}

Removing homeostatic regulation causes the largest AHR drop to 41.20\% by enlarging retrieval space, proving capacity control vital for mitigating retrieval hallucination. Replacing emotion-aware nonlinear decay with linear strategies severely degrades LTC to 62.80\%, particularly on long-context EvoEmo. These results confirm that homeostatic regulation prevents memory overload, while emotion-aware decay is essential for sustaining long-term affective consistency.
Overall, these ablation findings validate the effectiveness and rationality of our proposed EMMA framework.

\section{Conclusion}

Large Language Models and memory system agents have demonstrated remarkable capabilities in personalized conversation processing; 
however, substantial challenges remain in tracking and managing affective information over long-term interactions. 
In this study, we propose EMMA, an emotion-disentangled memory management framework for LLM agents. By integrating affective routing, dynamic information maintenance and archival, and a two-stage hybrid retrieval mechanism, EMMA provides a comprehensive solution for affective processing in long-term conversations.
Extensive evaluations on two affective long-term conversation datasets using five key metrics demonstrate that conventional semantic-centric memory architectures suffer from significant emotional information attenuation during prolonged interactions, whereas EMMA effectively alleviates these limitations and delivers superior retrieval accuracy, affective consistency, and retrieval efficiency.
Future research will focus on extending this differentiated memory processing paradigm to multimodal affective information and more complex interactive scenarios.



\bigskip

\bibliography{aaai2027}

\newpage
\appendix

\end{document}